\documentclass{article}
\usepackage[preprint]{neurips_2025_custom}
\usepackage{fix-cm}

\definecolor{linkColor}{rgb}{0.2,0.4,0.6}
\usepackage[utf8]{inputenc}
\usepackage[T1]{fontenc}
\usepackage[colorlinks=true,linkcolor=linkColor,citecolor=linkColor,filecolor=linkColor,urlcolor=linkColor]{hyperref}
\usepackage{url}
\usepackage{graphicx}
\usepackage{microtype}

\usepackage{amsmath}
\usepackage{amssymb}
\usepackage{amsfonts}
\usepackage{array}
\usepackage{booktabs}
\usepackage{caption}
\usepackage[inline]{enumitem}
\usepackage{tabularx}
\usepackage{listings}
\usepackage{xcolor}

\newcolumntype{L}[1]{>{\raggedright\arraybackslash}p{#1}}
\newcolumntype{R}[1]{>{\raggedleft\arraybackslash}p{#1}}
\newcolumntype{Y}{>{\raggedright\arraybackslash}X}

\setlist[itemize]{leftmargin=*, itemsep=2pt, topsep=4pt}
\setlist[enumerate]{leftmargin=*, itemsep=2pt, topsep=4pt}
\definecolor{codebg}{rgb}{0.97,0.97,0.97}
\definecolor{codekw}{rgb}{0.18,0.42,0.60}
\definecolor{codecomment}{rgb}{0.45,0.45,0.45}

\lstdefinestyle{pgr}{
  basicstyle=\ttfamily\scriptsize,
  backgroundcolor=\color{codebg},
  keywordstyle=\color{codekw}\bfseries,
  commentstyle=\color{codecomment}\itshape,
  stringstyle=\color{codecomment},
  breaklines=true,
  showstringspaces=false,
  frame=none,
  numbers=none,
  xleftmargin=6pt,
  aboveskip=6pt,
  belowskip=4pt,
  columns=fullflexible,
}
\title{Living, Governed Agent Memory in PostgreSQL: Continuous-Time Decaying Signals, Concept Overlays, and Self-Auditing Ontologies}
\author{%
Chandan Rajah\thanks{\texttt{chandan.rajah@gmail.com}} \\
Independent Researcher
}
\date{}

\begin{document}

\maketitle

\fancyhead[C]{\raisebox{-6pt}{\hspace{-32pt}\normalsize\bfseries
  Living, Governed Agent Memory in PostgreSQL}}

\begin{abstract}
\setlength{\parskip}{0.45\baselineskip}%
Long-lived agent memory fails after indexing, not only during retrieval: sources go stale or get retracted, shared entities bridge conflicting eras, flat entity graphs lose thematic structure, and schemas drift unchecked. Destructive overwrites erase historical recall, while SQL DELETE breaks least-privilege audit databases.

\texttt{post-graph-rag} (v1.23--v1.27) adds three strictly additive lifecycle layers inside one PostgreSQL database. Continuous-time Signals store unbounded latent direct and propagated accumulators with exact half-life decay, bounded tanh readout, bi-temporal and hub-safe ripples, and zero-residual retraction. A three-layer Concept overlay builds acyclic taxonomic DAGs and risk-tiered self-auditing ontologies. UPDATE-only tombstoning and batched provenance enforce least-privilege governance.

Across seven paired PostgreSQL 18 suites (frontier \texttt{gemini-3.6-flash} with an independent three-judge panel plus local models), we isolate each mechanism on fixed graphs. On all 78 LongMemEval knowledge-update instances, relation signals reach 97.44\% accuracy with 100\% rank neutrality, while hard chunk filtering reveals a destructive-overwrite cliff on historical/comparative queries (100.0\% to 28.6\%, McNemar p = 0.0020). Across five Boeing 10-K filings, naive retraction poisons 63.9\% of shared hubs and cuts relations by 91.0\%; hub-safe protection spares 36/36 hubs, and pre-top-k UPDATE-only tombstoning reaches 100.0\% unanimous accuracy with 1.0000 provenance accuracy and zero deletes. Concept overlays add +12.5 points on thematic synthesis (64.9\% blind pairwise win rate) with 100\% dossier suppression, safe-tier ontology promotion flags 12 signature violations, and six-partition retrieval sustains 14.62 QPS with 0.0\% leakage.

\medskip
\noindent\textbf{Code.} \href{https://github.com/crajah/post-graph-rag}{\texttt{post-graph-rag}} is the engine; \href{https://github.com/crajah/post-graph}{\texttt{post-graph}} is the PostgreSQL graph layer it builds on. Both are Apache 2.0 licensed and on PyPI.
\end{abstract}

\section{Introduction}
\label{sec:intro}

In our companion paper \citep{rajah2026postgraphrag}, we described the core architecture of \texttt{post-graph-rag} (v1.3--v1.22): a single-store PostgreSQL Graph RAG engine combining \texttt{pgvector} approximate nearest-neighbour search \citep{pgvector,malkov2020hnsw}, fail-closed extraction validation, bi-temporal relation supersession driven by document order, three-channel hybrid retrieval with validity-grounded synthesis, and an optional multi-step \texttt{agentic\_query()} search loop. That work established strong end-to-end retrieval accuracy across LongMemEval (94.0\%), full 10-conversation LoCoMo (91.39\% across all five categories over 1{,}986 questions), and ECT-QA (0.807).

However, production agent memory does not stop at initial ingestion and question answering. Once an agent memory graph operates continuously across months of evolving filings, conversations, architectural decisions, or multi-tenant workspaces, four post-indexing lifecycle failures dominate operational correctness:

\paragraph{1. Continuous-time relevance and trust drift.}
Facts extracted from a corpus do not remain equally trustworthy, salient, or operationally relevant forever. Static vector similarity treats a newly corroborated alert and an outdated speculative note identically. Yet naive score mutation or background cron-driven decay introduces write amplification, loses reversibility, and breaks determinism when a deployment inspects or retracts an earlier judgement.

\paragraph{2. Source contamination, cross-era hub bleed, and destructive retraction.}
When an upstream document is superseded, discredited, or recalled (for example, four older SEC Form 10-K filings beside a current FY2024 filing), two opposite failure modes appear. Deleting or overwriting old rows destroys audit trails, breaks least-privilege PostgreSQL roles that intentionally prohibit SQL \texttt{DELETE}, and catastrophically degrades historical or comparative questions that legitimately ask what held previously. Conversely, propagating a negative source signal blindly across \texttt{doc\_mentions} poisons high-degree cross-era hub entities (such as \texttt{Boeing Commercial Airplanes} or \texttt{Boeing 737 MAX}) that are still actively corroborated by current filings, collapsing graph traversal across the entire workspace.

\paragraph{3. Thematic fragmentation and historical dossier leakage.}
Entity-level graphs excel at concrete multi-hop linkage, and Leiden communities \citep{traag2019leiden} capture structural density, but neither provides explicit domain abstractions with canonical inclusion/exclusion boundaries (\texttt{scope\_in} / \texttt{scope\_out}), acyclic taxonomic inheritance (\texttt{is\_a}, \texttt{part\_of}), or cross-cutting conceptual dossiers. Moreover, if an LLM synthesises a rich dossier for a concept across five years of filings, injecting that dossier blindly into a point-in-time historical query (\texttt{as\_of="2006"}) leaks future events (such as 2024 safety groundings) straight into the synthesis prompt.

\paragraph{4. Unaudited schema drift.}
Even with extraction-time validation, open-ended corpora accumulate overloaded predicates, inverted triples, synonym sprawl, and incomplete entity descriptions. Automatically rewriting a production graph via unconstrained LLM schema edits is unsafe, whereas leaving the ontology unmonitored allows structural defects to compound silently.

\bigskip
\noindent This paper presents the living, governed memory extensions introduced in \texttt{post-graph-rag} v1.23.0--v1.27.0 and \texttt{post-graph} v1.19.0--v1.20.0. Our unifying architectural principle is to \textbf{separate non-destructive PostgreSQL storage from reversible, query-time lifecycle governance}. Every layer lives strictly inside the same PostgreSQL database (\texttt{schema\_per\_realm=True} with two-level realm/space isolation), preserves full auditability with zero destructive mutations, and degrades gracefully to strict identity when disabled.

Our specific contributions are:
\begin{enumerate}
\item \textbf{Continuous-Time Decaying Signals (Section~\ref{sec:signals}):} First-class named signal channels stored as compact JSONB latent accumulators (\texttt{direct\_z}, \texttt{propagated\_z}) with exact continuous-time exponential half-life decay evaluated at read and write time in SQL, bounded \texttt{tanh}/\texttt{softsign}/\texttt{clamp} readout, bi-temporal/dormancy/space-safe ripple propagation, negation sign-inversion semantics, built-in cross-era hub protection (\texttt{exclude\_shared\_hubs=True}), exact \texttt{0.000000}-residual retraction, read-time cold-start inference, and an opt-in \texttt{auto\_demote\_superseded\_signals} bridge.
\item \textbf{Three-Layer Semantic Concept Overlay and Self-Auditing Ontology (Section~\ref{sec:concepts_ontology}):} An additive \texttt{concepts} layer separating timeless definitions, zero-LLM deterministic telemetry, and opt-in evidence-cited dossiers over an acyclic \texttt{concept\_hierarchy} DAG with mandatory historical dossier suppression under \texttt{as\_of}/\texttt{as\_believed\_at}; paired with a three-tier (\texttt{low}/\texttt{medium}/\texttt{high}) ontology discovery, dry-run reconciliation preview, versioned persistence (\texttt{ontology\_specs}), and structural+semantic auditing loop.
\item \textbf{Least-Privilege Governance and Agent Tooling (Section~\ref{sec:governance}):} Strictly \texttt{UPDATE}-only \texttt{tombstone\_document()} (zero SQL \texttt{DELETE}s) with pre-\texttt{top\_k} \texttt{pgvector} exclusion, two-query batched \texttt{source\_doc\_keys} provenance, normalised cosine similarity, explicit \texttt{doc\_key} content-hash deduplication, and a 22-tool Model Context Protocol (MCP) server (\texttt{post-graph-rag-mcp}).
\item \textbf{Paired, Seven-Suite Empirical Evaluation (Section~\ref{sec:eval}):} Controlled evaluations on fixed PostgreSQL 18 graphs combining frontier \texttt{google/gemini-3.6-flash} (graded by an independent three-judge majority panel excluding Gemini) with local zero-cost suites. Alongside positive gains, we report three critical negative and mechanistic findings: (i) the destructive-overwrite cliff on historical/comparative LongMemEval queries (100.0\% down to 28.6\%, McNemar $p = 0.0020$), (ii) the failure mode of passive auto-salience on topic-shuffled frontier benchmarks ($-0.5$ pts across 1{,}157 LoCoMo QAs despite $+4.5$ pts on local 8B), and (iii) residual unfiltered entity-vertex exposure (32.5\%) uncovered by forensic bi-temporal leakage instrumentation.
\end{enumerate}

As in \citet{rajah2026postgraphrag}, we are explicit about scope: every number reported traces verbatim to reproducible harnesses in \texttt{post-graph-rag/evaluation/}, and Section~\ref{sec:limitations} bounds what single-run corpus ablations and benchmark subsets support.

\section{Related Work}
\label{sec:related}

\paragraph{Long-horizon agent memory and temporal knowledge graphs.}
Agent memory systems have moved rapidly from sliding-window buffers and flat vector logs \citep{packer2023memgpt} toward structured episodic and semantic graphs. GraphRAG \citep{edge2024graphrag} and LightRAG \citep{guo2024lightrag} pair entity extraction with community summaries or dual-level keyword retrieval, RAPTOR \citep{sarthi2024raptor} constructs recursive abstractive trees without an explicit graph, and HippoRAG \citep{gutierrez2024hipporag} together with HippoRAG~2 \citep{gutierrez2025hipporag2} run personalised PageRank over passage-linked graphs for non-parametric continual learning. For conversational and streaming agents, Mem0 \citep{chhikara2025mem0}, A-MEM \citep{xu2025amem}, Zep/Graphiti \citep{rasmussen2025zep}, TG-RAG \citep{han2025tgrag}, and selective-forgetting graph architectures \citep{rusu2026forgetting} introduce dynamic note linking, bi-level temporal hierarchies, or bi-temporal edge invalidation. A recurring tension across these systems is how conflicting updates are handled: destructive in-place consolidation (common in LLM-driven memory-editing pipelines that overwrite or prune prior facts) removes stale passages for current-state questions but silently breaks historical, comparative, and cumulative queries. Our paired 78-instance LongMemEval ablation (Section~\ref{sec:eval_lme}) quantifies this trade-off directly on identical graphs and motivates separating non-destructive storage from query-time opt-in governance.

\paragraph{Continuous-time decay and spreading activation.}
Cognitive architectures such as ACT-R \citep{anderson2004actr} model memory activation as a decaying function of access history, and classical spreading-activation networks \citep{collins1975spreading} propagate salience across semantic links. Recent LLM agent frameworks adapt these ideas directly: Generative Agents \citep{park2023generative} combine recency decay, importance, and relevance over flat reflection streams; MemoryBank \citep{zhong2024memorybank} schedules memory reinforcement and decay using an Ebbinghaus forgetting curve; and SYNAPSE \citep{jiang2026synapse} unifies episodic-semantic agent memory through spreading activation with lateral inhibition and temporal decay. Our Signals layer differs in four database-engineering respects: we store unbounded additive latent accumulators (\texttt{direct\_z}, \texttt{propagated\_z}) inside PostgreSQL JSONB so exponential half-life decay evaluates lazily in SQL with zero background sweeps; we gate propagation strictly on bi-temporal edge validity and dormancy; we enforce polarity sign-inversion on negated edges per channel; and we provide built-in cross-era hub protection (\texttt{exclude\_shared\_hubs=True}) alongside exact algebraic cancellation (\texttt{0.000000} residual) upon retraction.

\paragraph{Concept taxonomies, ontology induction, and graph auditing.}
Formal Semantic Web stacks enforce constraints through OWL/RDFS and SHACL shapes \citep{knublauch2017shacl}, whereas LLM knowledge-graph pipelines \citep{trajanoska2023kgllm,zhu2023llmkg} typically extract schemaless triples. Recent work bridges open extraction and schema induction: LLMs4OL \citep{babaeigiglou2023llms4ol} benchmarks LLM term typing, taxonomy discovery, and non-taxonomic relation learning; EDC \citep{zhang2024edc} introduces a three-phase extract-define-canonicalize pipeline to align open triples with a target schema; and AutoSchemaKG \citep{bai2025autoschemakg} dynamically induces entity, event, and concept schemas at web scale. In production agent memory, however, fully autonomous schema mutation risks silently corrupting live graphs. We complement dynamic induction with an explicit three-layer Concept overlay (separating timeless definitions, deterministic telemetry, and historical-safe dossiers over an acyclic DAG), partition discovered ontology proposals into explicit risk tiers (\texttt{low}, \texttt{medium}, \texttt{high}) with exact dry-run reconciliation previews, and persist versioned \texttt{ontology\_specs} for continuous structural and semantic self-auditing.

\paragraph{Database-native provenance, bi-temporal governance, and agent protocols.}
Bi-temporal data management separating valid time from transaction (belief) time is well established in relational database theory \citep{jensen1999temporal}, as is the distinction between why-provenance and where-provenance for tracing query outputs back to source records \citep{buneman2001provenance}. Co-locating \texttt{pgvector} indexes \citep{pgvector}, graph tables \citep{apacheage}, signals, concept overlays, and versioned ontologies in a single PostgreSQL database with per-realm schemas (\texttt{schema\_per\_realm=True}) allows \texttt{UPDATE}-only tombstoning, batched where-provenance (\texttt{source\_doc\_keys}), and multi-tenant isolation to inherit standard ACID transactions and least-privilege SQL grants. Exposing these governance operations via the Model Context Protocol \citep{anthropic2024mcp} gives autonomous agents a uniform JSON-RPC interface over tools, resources, and prompts.

\section{Single-PostgreSQL Living Memory Data Model}
\label{sec:datamodel}

\begin{figure}[t]
  \centering
  \includegraphics[width=0.98\linewidth]{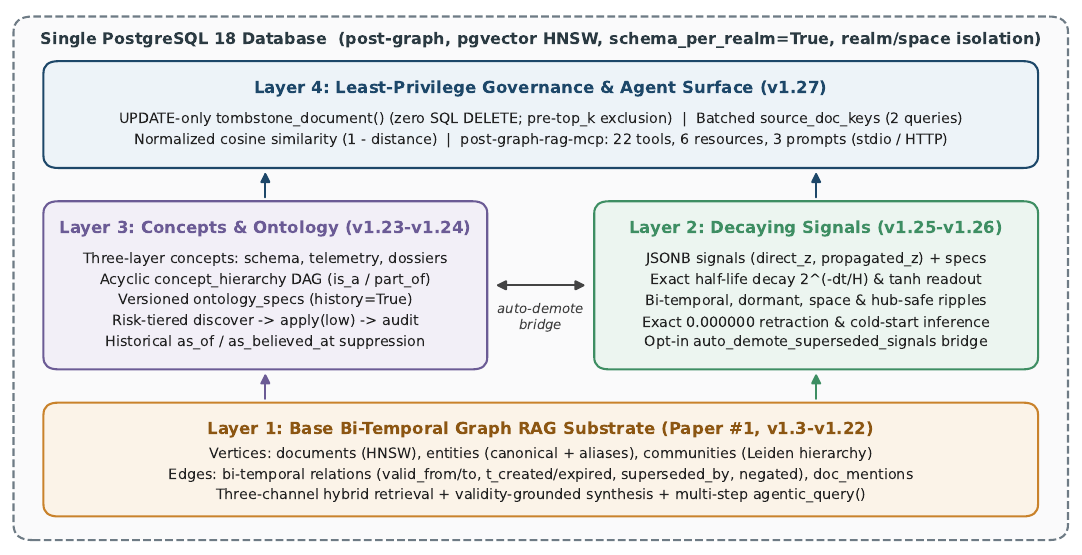}
  \caption{Layered architecture of living, governed agent memory inside one PostgreSQL 18 database. Layers 2 through 4 are strictly additive over the Paper~\#1 bi-temporal substrate (Layer 1): disabling signals, concepts, or ontology imposes zero schema breakage and exact 100\% retrieval rank neutrality.}
  \label{fig:arch}
\end{figure}

Figure~\ref{fig:arch} illustrates how the v1.23--v1.27 extensions layer cleanly over the base bi-temporal Graph RAG substrate inside one PostgreSQL 18 database managed through \texttt{post-graph} (\texttt{schema\_per\_realm=True}, two-level \texttt{realm}/\texttt{space} partitioning).

Table~\ref{tab:tables} enumerates the tables provisioned per realm. Base vertices (\texttt{documents}, \texttt{entities}, \texttt{communities}) and the additive \texttt{concepts} vertex table each carry a \texttt{vector(d)} column indexed with \texttt{pgvector} HNSW and an optional JSONB \texttt{signals} column. Overlay edge tables (\texttt{concept\_hierarchy}, \texttt{concept\_associations}, \texttt{entity\_concepts}, \texttt{relation\_concepts}, \texttt{community\_concepts}) are deliberately lean (\texttt{temporal\_keys=()}, \texttt{history=False}) so foreign keys cascade automatically on endpoint cleanup while avoiding redundant shadow-table overhead. Conversely, \texttt{ontology\_specs} enables \texttt{history=True} so every promoted ontology version is preserved automatically. All signal specifications persist in \texttt{\_pg\_signal\_specs} within the same realm.

\begin{table}[t]
\centering
\footnotesize
\setlength{\tabcolsep}{4pt}
\caption{PostgreSQL tables provisioned per realm across the base substrate (Paper~\#1) and the v1.23--v1.27 living-memory overlays. Every table is partitioned by \texttt{realm} and \texttt{space} via \texttt{post-graph}.}
\label{tab:tables}
\begin{tabularx}{\linewidth}{@{}lllL{1.65cm}Y@{}}
\toprule
Layer & Table & Kind & Vec / Sig & Role \\
\midrule
Base (v1.3) & \texttt{documents} & Vertex & HNSW / JSONB & Chunk text, \texttt{doc\_key}, \texttt{content\_hash}, \texttt{tombstoned} \\
Base (v1.3) & \texttt{entities} & Vertex & HNSW / JSONB & Canonical entities, aliases, \texttt{dormant\_since} \\
Base (v1.3) & \texttt{communities} & Vertex & HNSW / JSONB & Hierarchical Leiden summaries \\
Base (v1.3) & \texttt{relations} & Edge & HNSW / JSONB & Bi-temporal triples (\texttt{valid\_from/to}, \texttt{t\_created/expired}, \texttt{superseded\_by}, \texttt{negated}) \\
Base (v1.3) & \texttt{doc\_mentions} & Edge & None / None & Chunk-to-entity provenance links \\
Base (v1.3) & \texttt{community\_members/children} & Edge & None / None & Community membership and hierarchy \\
\midrule
Concepts (v1.23) & \texttt{concepts} & Vertex & HNSW / JSONB & Three-layer concepts (\texttt{depth}, \texttt{origin}, \texttt{kind}, \texttt{dirty}) \\
Concepts (v1.23) & \texttt{concept\_hierarchy} & Edge & None / JSONB & Acyclic taxonomic DAG (\texttt{is\_a}, \texttt{part\_of}) \\
Concepts (v1.23) & \texttt{concept\_associations} & Edge & None / JSONB & Lateral links (\texttt{depends\_on}, \texttt{contrasts\_with}, \texttt{relates\_to}) \\
Concepts (v1.23) & \texttt{entity\_concepts} & Edge & None / JSONB & Entity grounding (\texttt{instance\_of}, \texttt{exemplifies}, \texttt{implements}) \\
Concepts (v1.23) & \texttt{relation\_/community\_concepts} & Edge & None / None & Claim (\texttt{supports}/\texttt{contradicts}) and community bridges \\
Ontology (v1.24) & \texttt{ontology\_specs} & Vertex & None / None & Versioned promoted rules (\texttt{history=True}) \\
Signals (v1.25) & \texttt{\_pg\_signal\_specs} & Meta & None / None & Persisted \texttt{SignalSpec} and \texttt{RipplePolicy} definitions \\
\bottomrule
\end{tabularx}
\end{table}

\section{Continuous-Time Decaying Signals}
\label{sec:signals}

\subsection{Unbounded Latent Accumulators and Exact Continuous-Time Decay}

A naive way to attach trust or salience scores to graph nodes is to store a bounded scalar $s \in [-1, 1]$ and run a periodic background job that multiplies every row by a decay constant. That design fails three ways in a transactional database: periodic full-table rewrites cause write amplification, clamping loses commutativity and prevents exact retraction after saturation, and direct assertions become indistinguishable from neighbour-propagated influence.

\texttt{post-graph} (\texttt{post\_graph/signals.py}) resolves all three by storing, per named channel $c$ inside a row's JSONB \texttt{signals} map, two unbounded latent accumulators $(z_d, z_p)$ (direct and propagated), a UTC timestamp $t_0 = \texttt{updated\_at}$, a self-describing half-life $H \in (0, \infty) \cup \{\text{None}\}$, and a squash function $\sigma \in \{\tanh, \text{softsign}, \text{clamp}\}$. At any evaluation or write instant $t \ge t_0$, the exact continuous-time exponential decay factor is:
\begin{equation}
\lambda(t_0, t; H) =
\begin{cases}
1 & \text{if } H = \text{None} \text{ or } t \le t_0, \\
0 & \text{if } (t - t_0)/H \ge 1000, \\
2^{-(t - t_0)/H} & \text{otherwise.}
\end{cases}
\label{eq:decay}
\end{equation}
Upon applying an additive impulse $(\Delta_d, \Delta_p)$ at time $t$, both latent accumulators decay atomically in SQL (\texttt{sql\_atomic\_signal\_jsonb\_expr}) before adding the impulse:
\begin{equation}
z_d(t) = z_d(t_0)\cdot \lambda(t_0, t; H) + \Delta_d,
\qquad
z_p(t) = z_p(t_0)\cdot \lambda(t_0, t; H) + \Delta_p,
\label{eq:latent_update}
\end{equation}
and the bounded readout in $[-1, 1]$ evaluated at query time (\texttt{sql\_signal\_value\_expr}) is:
\begin{equation}
s(t) = \sigma\!\big(z_d(t) + z_p(t)\big),
\qquad
\text{where } \tanh(z) = \frac{e^{2z}-1}{e^{2z}+1} \text{ (clamped to } \pm 1 \text{ for } |z| > 20\text{).}
\label{eq:squash}
\end{equation}
Because exponential decay distributes over addition ($\lambda(t_1, t_2)\lambda(t_0, t_1) = \lambda(t_0, t_2)$), lazy evaluation at read/write time is mathematically identical to continuous background decay with zero cron jobs and $O(1)$ JSONB storage per active channel. Setting a bounded target value $v \in [-1, 1]$ maps back to latent space via $\sigma^{-1}$ (clamping smooth endpoints to $\pm(1 - 10^{-6})$ so latent accumulators remain finite).

\subsection{Bi-Temporal, Dormant, Space-Safe, and Polarity-Aware Ripples}

When an impulse $\Delta_d$ is emitted on an origin vertex (entity, concept, or document chunk), \texttt{\_compute\_vertex\_wave()} propagates attenuated impulses into \texttt{propagated\_z} of neighbouring vertices up to \texttt{max\_hops} (default 2) and \texttt{max\_targets} (default 250 in RAG policies), pruning steps whose $|\text{impulse}| < \texttt{min\_magnitude}$ (default $0.01$). A \texttt{forbidden\_origins} set guarantees zero self-echo back to the origin. Two wave-aggregation modes are supported: strongest-path Dijkstra expansion (\texttt{path\_aggregation="max"}, default) and cycle-free simple-path diffusion (\texttt{path\_aggregation="sum"}).

For a candidate hop $h$ traversing edge $e$ from vertex $u$ to vertex $v$, the RAG attenuation metric (\texttt{make\_rag\_attenuation\_metric()}) computes:
\begin{equation}
\alpha(u, e, v, h) =
\begin{cases}
0 & \text{if } e \text{ is expired, superseded, or dormant,}\\
0 & \text{if } v \text{ is dormant, or } u/v \text{ is excluded,}\\
\gamma \cdot \tilde{w}(e) \cdot p(e) \cdot c(u, v) \cdot d(u) & \text{otherwise,}
\end{cases}
\label{eq:attenuation}
\end{equation}
where $\gamma = \texttt{hop\_decay} \in (0, 1]$, $\tilde{w}(e) \in (0, 1]$ normalises edge affinity (either \texttt{confidence} $\in [0, 1]$ on concept links or $\min(1, \texttt{weight}/10)$ on extracted relations, or a live \texttt{edge\_signal}), $c(u, v) = \cos(\mathbf{e}_u, \mathbf{e}_v)$ when \texttt{use\_embedding\_similarity=True} (else $1$), and $d(u) = \deg(u)^{-1/2}$ when \texttt{degree\_damping=True} (else $1$). Crucially, \texttt{scope="space"} (the default) restricts neighbour fetches strictly to the origin tenant partition so shared entity names in sibling spaces or foreign realms receive zero ripple.

Polarity on explicitly negated relations (\texttt{payload.negated=True}) is controlled per channel by \texttt{allow\_sign\_inversion}:
\begin{equation}
p(e) =
\begin{cases}
-1 & \text{if } e.\texttt{negated} \text{ and } \texttt{allow\_sign\_inversion=True}, \\
0 & \text{if } e.\texttt{negated} \text{ and } \texttt{allow\_sign\_inversion=False}, \\
+1 & \text{otherwise.}
\end{cases}
\end{equation}
Table~\ref{tab:builtin_channels} summarises the three built-in overridable RAG channels. On \texttt{trust} and \texttt{relevance}, a negated relation flips sign (distrusting a claim connected via a denial propagates opposite polarity); on \texttt{salience}, \texttt{allow\_sign\_inversion=False} blocks propagation across denials rather than creating negative recency.

\begin{table}[t]
\centering
\footnotesize
\setlength{\tabcolsep}{4.5pt}
\caption{Built-in overridable RAG signal channels defined in \texttt{post\_graph\_rag/signals.py}. Callers may register and persist arbitrary custom channels in \texttt{\_pg\_signal\_specs}.}
\label{tab:builtin_channels}
\begin{tabularx}{\linewidth}{@{}lrrccY@{}}
\toprule
Channel & Half-Life & \texttt{hop\_decay} & Degree Damp & Sign Invert & Intended Memory Role \\
\midrule
\texttt{trust} & 90 days & 0.5 & Yes & Yes & Verification, factual confidence, and supersession auto-demotion \\
\texttt{salience} & 14 days & 0.6 & Yes & No & Recency and passive retrieval-access activation \\
\texttt{relevance} & 30 days & 0.5 & Yes & Yes & Task-scoped usefulness feedback across sessions \\
\bottomrule
\end{tabularx}
\end{table}

\subsection{Hub-Safe Source Retraction, Exact Cancellation, and Cold-Start Inference}

\paragraph{Cross-era hub bleed and \textnormal{\texttt{exclude\_shared\_hubs=True}}.}
Source-level signals (\texttt{emit\_source\_signal(doc\_key\_or\_source, channel, delta, propagate=True)}) apply an impulse to every chunk of a document and ripple across \texttt{doc\_mentions} into entities mentioned by that source. On multi-year corpora, however, high-degree domain hubs (such as \texttt{Boeing Commercial Airplanes} or \texttt{Boeing 737 MAX}) appear in both obsolete filings and the current authoritative filing. Naively propagating negative trust from obsolete chunks into shared hubs drives those hubs toward $-1.0$, severing graph traversal for live queries (Section~\ref{sec:eval_boeing}). Setting \texttt{exclude\_shared\_hubs=True} queries \texttt{doc\_mentions} to identify every entity mentioned by at least one other active (non-tombstoned) document chunk in the same scope and wraps the active \texttt{RipplePolicy} non-mutably via \texttt{with\_excluded\_entity\_ids()}, blocking propagation into or out of shared hubs while still demoting every sole-source entity exclusive to the retracted filing.

\paragraph{Exact algebraic retraction.}
Because \texttt{direct\_z} and \texttt{propagated\_z} are unbounded and decay identically under Eq.~(\ref{eq:decay}), calling \texttt{clear\_vertex\_signal()} or \texttt{clear\_source\_signal()} computes the exact decayed negative delta $\Delta_{\text{clear}} = -z_d(t)$ and ripples the exact negated wave through the same policy, restoring both origin and affected neighbours to $0.000000$ residual without disturbing any independent signals emitted from other origins.

\paragraph{Retrieval modulation, cold-start inference, and supersession bridge.}
During \texttt{query\_data()}, when \texttt{enable\_signals=True} and a channel $c$ is active with weight $w \in [0, 1]$, positive retrieval scores (chunks, entities, relations, and concepts) are modulated multiplicatively:
\begin{equation}
r'(x) = r(x) \cdot \big(1 + w \cdot s_c(x, t)\big).
\label{eq:modulate}
\end{equation}
When $s_c(x, t) = 0$ or $w = 0$, Eq.~(\ref{eq:modulate}) equals $r(x)$ identically, guaranteeing strict zero-signal rank neutrality. Callers may additionally pass an opt-in query-time floor \texttt{min\_signal} $\in [-1, 1]$ to exclude items with strongly negative signals, and \texttt{include\_signals\_in\_context=True} appends compact tags such as \texttt{[signals: trust=+0.82]} to retrieved prompt items. For newly ingested entities that have never received a direct signal, \texttt{infer\_vertex\_signal()} reverses the ripple direction on read, pulling attenuated \texttt{direct\_z} values from active neighbours without mutating storage. Finally, enabling \texttt{auto\_demote\_superseded\_signals=True} bridges bi-temporal supersession (Paper~\#1) to the Signals layer: whenever a functional predicate or exclusive predicate group closes an older relation edge, the store automatically emits a non-propagating \texttt{trust} impulse ($\Delta = -0.75$, yielding $\tanh(-0.75) = -0.635149$) directly on the superseded edge while leaving the winning edge and endpoint entities untouched.

\section{Semantic Concept Overlay and Self-Auditing Ontologies}
\label{sec:concepts_ontology}

\subsection{Three-Layer Semantic Concepts and Acyclic DAG Construction}

Leiden communities \citep{traag2019leiden} partition an entity graph by structural modularity, which is useful for broad corpus summaries but lacks stable domain semantics: community boundaries shift whenever new documents are indexed, and two thematically identical entities in disconnected components never land in the same cluster. \texttt{post-graph-rag} v1.23.0 introduces a strictly additive \texttt{concepts} overlay organised into three clean layers on each \texttt{Concept} vertex:
\begin{enumerate}
\item \textbf{Timeless semantic schema:} canonical \texttt{name}, \texttt{aliases}, \texttt{kind} (\texttt{taxonomic}, \texttt{thematic}, \texttt{mechanism}, \texttt{risk}, \texttt{metric}, \texttt{principle}), domain \texttt{definition}, explicit \texttt{scope\_in} and \texttt{scope\_out} boundaries, and a \texttt{locked} flag protecting user-seeded concepts (\texttt{seed\_concepts()}) from automatic renaming or merge-away.
\item \textbf{Deterministic zero-LLM telemetry (\texttt{ConceptTelemetry}):} entity count, active/negated/superseded relation counts, community count, document count, earliest/latest validity dates, and structural salience computed deterministically from linked edges.
\item \textbf{Opt-in evidence-grounded dossiers (\texttt{ConceptDossier}):} synthesised when \texttt{build\_concepts(synthesize\_dossiers=True)} is enabled, containing a corpus-grounded \texttt{summary}, \texttt{key\_claims} citing concrete entity/relation IDs, explicit \texttt{tensions} pairing supporting and contradicting IDs, and a \texttt{temporal\_evolution} narrative tracing validity and supersession shifts.
\end{enumerate}

Induction (\texttt{build\_concepts()}) runs in three stages. First, \texttt{cluster\_by\_embedding()} performs deterministic greedy centroid clustering (default cosine threshold $0.72$, max cluster size $16$) over entities and relations sorted canonically by kind, name, and ID, grouping semantically related items even when they never co-occurred in one document or community. Second, an LLM (\texttt{role="concept"}) induces generalisable concepts (reusing locked/existing concepts whenever \texttt{scope\_in} matches), grounds entities (\texttt{instance\_of}, \texttt{exemplifies}, \texttt{implements}) and relations (\texttt{supports}, \texttt{contradicts}) with calibrated confidence, and proposes inter-concept edges. Third, hierarchical edges (\texttt{is\_a}, \texttt{part\_of}) are written into \texttt{concept\_hierarchy} under cycle enforcement (\texttt{CyclicReferenceError} rejection, guaranteeing a strict DAG verifiable by Kahn topological sort), while lateral edges (\texttt{depends\_on}, \texttt{contrasts\_with}, \texttt{relates\_to}) populate \texttt{concept\_associations}, and \texttt{community\_concepts} bridges Leiden clusters to overlapping concepts.

\subsection{Point-in-Time Historical Dossier Suppression}

Synthesised concept dossiers intentionally integrate evidence across the full temporal span of a corpus (for instance, summarising Boeing's aviation safety trajectory from FY2006 through the FY2024 737-9 door-plug grounding). Consequently, injecting a pre-computed dossier during a point-in-time historical query (\texttt{as\_of="2006"} or \texttt{as\_believed\_at}) would leak post-cutoff knowledge straight into the prompt. \texttt{query\_data()} enforces a deterministic safety invariant: whenever either \texttt{as\_of} or \texttt{as\_believed\_at} is specified, all concept dossiers (\texttt{summary}, \texttt{key\_claims}, \texttt{tensions}, \texttt{temporal\_evolution}) are stripped from retrieved concept context, leaving only timeless concept definitions and temporally filtered base relations and chunks. Section~\ref{sec:eval_concepts} empirically verifies 100\% dossier suppression while revealing an important secondary leakage vector in unfiltered entity-vertex descriptions.

\subsection{Risk-Tiered Ontology Discovery, Safe Promotion, and Self-Auditing}

\texttt{post-graph-rag} v1.24.0 pairs the Concept overlay with a unified ontology lifecycle (\texttt{post\_graph\_rag/ontology.py}) comprising three operations:

\paragraph{Discovery (\textnormal{\texttt{discover\_ontology()}}).}
Deterministic graph analysis computes predicate subject fan-out, distinct subject counts, chronological replacement patterns, domain/range concept co-occurrence matrices, entity/relation Jaccard overlap, vector dispersion for broad concepts, and outbound slot fill rates. Targeted LLM verification (\texttt{role="concept"}) filters statistical candidates against domain semantics (preventing naturally multi-valued predicates like \texttt{works\_with} from being misclassified as functional on small samples) and emits an \texttt{OntologyProposal} partitioned into three explicit risk tiers:
\begin{itemize}
\item \textbf{Low risk (non-mutating schema additions):} \texttt{predicate\_signatures} (domain concept $\to$ predicate $\to$ range concept), expected \texttt{ConceptSlot} declarations (required/optional), and concept \texttt{disjointness} rules.
\item \textbf{Medium risk (taxonomic restructuring):} \texttt{concept\_merges} (never placing a \texttt{locked=True} concept as the merge source) and \texttt{concept\_splits} of overly broad concepts.
\item \textbf{High risk (graph-reconciling rules):} \texttt{functional\_predicates}, \texttt{predicate\_aliases}, and \texttt{exclusive\_groups}. Before promotion, \texttt{\_compute\_reconciliation\_preview()} runs an exact dry-run chronological simulation over active non-negated relations to report the exact edge IDs that would be superseded.
\end{itemize}

\paragraph{Promotion (\textnormal{\texttt{apply\_ontology()}}).}
Callers promote proposals selectively via \texttt{allowed\_risk\_tiers} (default safe tier \texttt{("low",)}, matching \texttt{discover\_ontology(auto\_apply="safe")}). Accepted rules increment the monotonic version counter and persist in the \texttt{ontology\_specs} vertex table (\texttt{history=True}), ensuring new \texttt{GraphRAG} client instances reload the active specification automatically.

\paragraph{Self-Auditing (\textnormal{\texttt{audit\_ontology()}}).}
Deterministic checks validate every active relation against promoted domain/range signatures (with taxonomic ancestor closure over \texttt{concept\_hierarchy}), test grounded entities for missing required \texttt{ConceptSlot} predicates, check for \texttt{disjointness} violations, and compute a composite \texttt{coverage\_completeness} score. Optional LLM analysis (\texttt{include\_llm\_analysis=True}) interprets structural findings, flags benign false positives, detects semantic defects such as overloaded predicates or inverted triples, and generates prioritised follow-up questions.

\section{Least-Privilege Governance, Provenance, and Agent Surface}
\label{sec:governance}

Enterprise deployments frequently run application agents under PostgreSQL roles granted \texttt{SELECT}, \texttt{INSERT}, and \texttt{UPDATE}, deliberately withholding \texttt{DELETE} to prevent accidental or prompt-injected data destruction. Furthermore, regulated domains require exact document lineage on every retrieved entity and relation so downstream auditors can trace every synthesised claim back to authoritative filings. \texttt{post-graph-rag} v1.27.0 introduces four governance primitives:

\paragraph{\textnormal{\texttt{UPDATE}}-only \textnormal{\texttt{tombstone\_document()}}.}
Unlike hard deletion, \texttt{tombstone\_document(doc\_key, space=..., reason=...)} executes strictly \texttt{SELECT} and \texttt{UPDATE} statements: (1) it patches matching live chunks in \texttt{documents} with \texttt{tombstoned=True}, \texttt{tombstoned\_at=<utc\_iso>}, and optional \texttt{tombstone\_reason}; (2) it withdraws those chunk IDs from \texttt{relations.payload->'sources'}, marking sole-source relations dormant; and (3) it refreshes dormancy on affected entities and concepts by counting only non-tombstoned mentions. Crucially, unlike post-retrieval signal filtering (which filters \emph{after} \texttt{pgvector} returns \texttt{top\_k} candidates), tombstoned chunks are excluded inside the \texttt{pgvector} SQL \texttt{WHERE} clause \emph{before} \texttt{LIMIT top\_k}. As Section~\ref{sec:eval_boeing} proves, pushing exclusion pre-\texttt{top\_k} multiplies live authoritative chunk recall by $2.64\times$ on heavily contaminated corpora while keeping 100\% of historical rows intact in PostgreSQL and guaranteeing idempotent repeat invocations.

\paragraph{Batched \textnormal{\texttt{source\_doc\_keys}} provenance and normalised similarity.}
Passing \texttt{include\_provenance=True} to \texttt{query\_data()} resolves the sorted distinct list of non-tombstoned \texttt{doc\_key} values backing every returned entity and relation in exactly two batched SQL queries (\texttt{get\_entity\_source\_doc\_keys()} and \texttt{get\_relation\_source\_doc\_keys()}), avoiding $N+1$ lookups and respecting space isolation. When omitted (\texttt{include\_provenance=False}, default), zero extra queries run. All vector-retrieved chunks and entities also expose raw cosine \texttt{distance} alongside bounded \texttt{similarity} $= 1 - \texttt{distance}$ (exact to machine precision) for downstream confidence gating. Explicit \texttt{doc\_key} ingestion further supports content-hash deduplication: unchanged documents return immediately without LLM or embedding calls, while modified documents rotate chunks atomically under the same key.

\paragraph{Agent MCP surface (\textnormal{\texttt{post-graph-rag-mcp}}).}
To expose living, governed memory directly to coding and research agents, \texttt{post-graph-rag-mcp} packages the full v1.27 lifecycle over Model Context Protocol (\texttt{stdio} and \texttt{streamable-http}) with 22 tools spanning core memory (\texttt{remember}, \texttt{recall}, \texttt{recall\_as\_of}, \texttt{trace\_history}, \texttt{ingest\_documents}, \texttt{changes\_since}, \texttt{configure\_memory\_rules}, \texttt{tombstone\_document}), semantic concepts (\texttt{seed\_concepts}, \texttt{ground\_to\_concept}, \texttt{build\_concepts}, \texttt{list\_concepts}, \texttt{inspect\_concept}, \texttt{get\_concept\_hierarchy}), self-auditing ontology (\texttt{get\_ontology}, \texttt{discover\_ontology}, \texttt{apply\_ontology}, \texttt{audit\_ontology}), and continuous-time signals (\texttt{emit\_signal} with entity/concept/relation/source targets and \texttt{exclude\_shared\_hubs}, \texttt{clear\_signal}, \texttt{get\_top\_by\_signal}, \texttt{infer\_signals}), alongside 6 read-only status resources and 3 workflow prompts.

\section{Empirical Evaluation}
\label{sec:eval}

We evaluate every mechanism across seven real PostgreSQL 18 suites (\texttt{post-graph==1.19.0--1.20.0}, \texttt{post-graph-rag==1.25.0--1.27.0}, \texttt{schema\_per\_realm=True}, zero raw SQL). Following the paired-ablation protocol established in \citet{rajah2026postgraphrag}, every multi-arm comparison freezes a single indexed PostgreSQL graph and pre-extracted query keywords across arms so measured deltas isolate the mechanism rather than re-indexing variance.

For all frontier cloud suites (Suites 2, 3, 4b, and 7), extraction and answer synthesis use \texttt{google/gemini-3.6-flash} (unlimited context tokens, full reasoning) with \texttt{google/gemini-embedding-001} (1536-d) and \texttt{openai/gpt-oss-120b} auxiliary keyword extraction via OpenRouter/LiteLLM. Every answer is graded by an independent three-judge majority panel (\texttt{openai/gpt-oss-120b}, \texttt{deepseek/deepseek-v4.1-flash-1017}, \texttt{qwen/qwen3.8-flash}) that strictly excludes the answering model family. Table~\ref{tab:suite_overview} summarises all seven suites and exact API spend.

\begin{table}[t]
\centering
\footnotesize
\setlength{\tabcolsep}{3.5pt}
\caption{Overview of the seven empirical evaluation suites reported in Section~\ref{sec:eval}. Local suites run at \$0.00 API cost via Ollama (\texttt{qwen3:8b} / \texttt{nomic-embed-text}); frontier suites use \texttt{google/gemini-3.6-flash} with an independent 3-judge majority panel excluding Gemini.}
\label{tab:suite_overview}
\begin{tabularx}{\linewidth}{@{}cL{3.1cm}lrY@{}}
\toprule
\# & Benchmark / Corpus & Model & Spend & Key Finding \\
\midrule
1 & Wikipedia 4-article core signals & \texttt{qwen3:8b} & \$0.00 & 100\% rank neutrality; 0.0 decay/retraction err; 76.2\% cold-start sign acc \\
2 & LongMemEval KU (78/78) & \texttt{g3.6-flash} & \$4.01 & 97.44\% rel-only; 78/78 neutral; hard filter drops hist/comp 100\%$\to$28.6\% ($p{=}0.002$) \\
3 & Boeing 5$\times$ 10-K (20 Qs, 4 arms) & \texttt{g3.6-flash} & \$2.69 & Naive bleed poisons 63.9\% hubs (-91\% rels); hub-safe 36/36; tombstone 100\% (2.64$\times$ live) \\
4 & LoCoMo salience (44 / 1{,}157 Qs) & \texttt{qwen3}/\texttt{g3.6} & \$24.57 & Local +4.5 pts (72.7\%$\to$77.3\%); frontier $-0.5$ pts (86.5\%$\to$86.0\%, Adv +1.5 pts) \\
5 & v1.27 provenance \& tombstone & \texttt{nomic-emb} & \$0.00 & 5/5 PASS; 1.0000 P/R provenance; 0.00e+00 cosine err; 0.63\,ms dedup; 0 mirror leak \\
6 & Multi-tenant 6-partition stress & \texttt{nomic-emb} & \$0.00 & 14.62 QPS; 0.0\% tenant leak; 100\% R@5; 0.000000 residual across 465 vertices \\
7 & Boeing 5$\times$ 10-K Concepts/Ont. & \texttt{g3.6-flash} & \$1.67 & +12.5 pts (87.5\%, 64.9\% pair win); 100\% dossier suppress; 12 sig violations; 0.0 auto-demote \\
\bottomrule
\end{tabularx}
\end{table}

\subsection{Suite 1: Core Signal Invariants, Continuous-Time Decay, and Cold-Start Inference}
\label{sec:eval_core}

Over four Wikipedia articles (\texttt{Ada Lovelace}, \texttt{Charles Babbage}, \texttt{Analytical Engine}, \texttt{Difference Engine}; 47 entities, 58 relations; local Ollama \texttt{qwen3:8b} + \texttt{nomic-embed-text}, \$0.00 cost), all five core signal invariants passed:
\begin{itemize}
\item \textbf{Zero-signal neutrality:} With \texttt{enable\_signals=True} and no emitted signals, retrieved entity and relation rankings matched baseline identically (100\% entity order, 100\% relation order, median latency overhead $-54.2$\,ms within noise).
\item \textbf{Monotonic ripple, bi-temporal/space safety, and retraction:} Emitting a seed signal on \texttt{Analytical engine} (degree 10) updated 28 targets with strict monotonic attenuation: hop-0 $0.7616 >$ hop-1 mean $0.4621$ ($n=9$) $>$ hop-2 mean $0.2449$ ($n=19$). Leakage across bi-temporally expired relations was $0.0$; leakage into an isolated sibling space was $0$; \texttt{clear\_entity\_signal()} restored all 28 targets with maximum residual $0.0$.
\item \textbf{Exact continuous-time decay:} Auto-salience ($H = 14$ days) on top entity \texttt{Augusta Ada King, Countess of Lovelace} measured $0.6351$ at $t_0$, $0.3584$ at $+14$\,d (exact analytical $\tanh(z_0 \cdot 2^{-1}) = 0.3584$), and $0.0935$ at $+42$\,d (exact $0.0935$), with maximum absolute error $0.000000$ (Figure~\ref{fig:ripple_decay}a).
\item \textbf{Cold-start inference:} Holding out 35 unlabelled entities across two promoted/demoted clusters yielded 60.0\% neighbourhood inference coverage (21/35) and 76.2\% sign accuracy (mean $+0.5357$ on positive cluster members such as \texttt{Lord Byron} $+0.5368$, \texttt{William King} $+0.5777$, and \texttt{Turing-complete} $+0.5638$).
\end{itemize}

\subsection{Suite 2: Full 78/78 LongMemEval \textnormal{\texttt{knowledge-update}} Paired Signals Ablation}
\label{sec:eval_lme}

To test whether signals improve knowledge-update resolution at scale without breaking non-current questions, we indexed all 78 \texttt{knowledge-update} instances from LongMemEval \citep{wu2024longmemeval} (\texttt{oracle.json}: 156 sessions, 156 chunks, 1{,}005 entities, 1{,}007 relations) into isolated per-instance PostgreSQL realms and evaluated four paired arms over each frozen graph (\texttt{mode="mix"}, \texttt{top\_k=14}, unlimited tokens, \texttt{signal\_channel="recency\_trust"}, \texttt{signal\_weight=0.65}, \texttt{min\_signal=-0.2}; 312 graded answers, \$4.0093 total spend). Older sessions received negative \texttt{recency\_trust} signals while the newest session received positive \texttt{recency\_trust}.

\begin{figure}[t]
  \centering
  \includegraphics[width=0.98\linewidth]{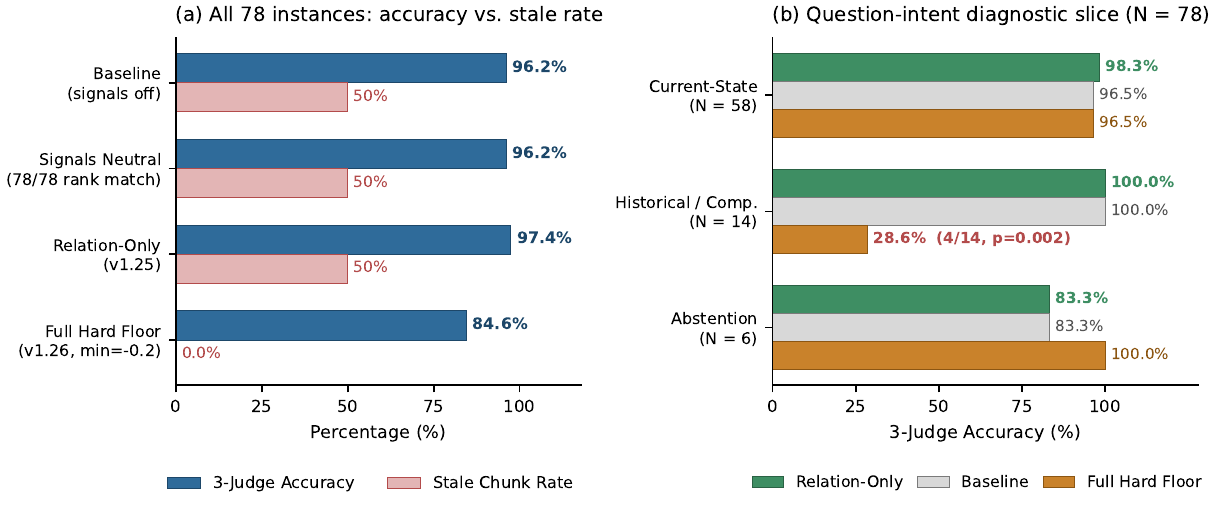}
  \caption{Suite 2 (78/78 LongMemEval \texttt{knowledge-update}): (a) Overall 4-arm accuracy against stale-session chunk contamination, confirming 100.0\% (78/78) exact rank neutrality across chunks, entities, and relations; (b) Question-intent diagnostic slice revealing the destructive-overwrite cliff on historical/comparative questions (100.0\% down to 28.6\%, McNemar $p = 0.0020$) when hard chunk suppression is applied unconditionally.}
  \label{fig:lme_ku}
\end{figure}

The independent three-judge panel achieved \textbf{98.40\% unanimous 3/3 agreement} (307/312 answers; per-judge majority agreement: \texttt{qwen/qwen3.8-flash} 100.00\%, \texttt{deepseek/deepseek-v4.1-flash-1017} 99.36\%, \texttt{openai/gpt-oss-120b} 99.04\%). Table~\ref{tab:lme_ku} and Figure~\ref{fig:lme_ku} present both the unfiltered 78-instance results and the diagnostic breakdown by question intent.

\begin{table}[t]
\centering
\footnotesize
\setlength{\tabcolsep}{3.5pt}
\caption{Suite 2: Paired 4-arm ablation over all 78 LongMemEval \texttt{knowledge-update} instances (\texttt{google/gemini-3.6-flash}, independent 3-judge majority panel, 98.40\% unanimous 3/3 agreement). Exact two-sided McNemar $p$-values compare each arm against \texttt{baseline}.}
\label{tab:lme_ku}
\begin{tabularx}{\linewidth}{@{}Yrrrrrrr@{}}
\toprule
Arm & All 78 & $\Delta$ & $p$ & Stale & Current ($58$) & Hist/Comp ($14$) & Abstain ($6$) \\
\midrule
\texttt{baseline} & 75/78 (96.2\%) & -- & -- & 50.0\% & 56/58 (96.5\%) & 14/14 (100\%) & 5/6 (83.3\%) \\
\texttt{signals\_neutral} & 75/78 (96.2\%) & +0.0 & 1.000 & 50.0\% & 55/58 (94.8\%) & 14/14 (100\%) & 6/6 (100\%) \\
\texttt{relation\_only} (v1.25) & \textbf{76/78 (97.4\%)} & \textbf{+1.3} & 1.000 & 50.0\% & \textbf{57/58 (98.3\%)} & \textbf{14/14 (100\%)} & 5/6 (83.3\%) \\
\texttt{full\_chunk+rel} (v1.26) & 66/78 (84.6\%) & $-11.5$ & 0.023 & \textbf{0.0\%} & 56/58 (96.5\%) & \textbf{4/14 (28.6\%)} & \textbf{6/6 (100\%)} \\
\bottomrule
\end{tabularx}
\end{table}

Three findings stand out from Suite 2:
\begin{enumerate}
\item \textbf{Exact zero-signal neutrality at scale:} Comparing \texttt{signals\_neutral} against \texttt{baseline} across all 78 instances produced \textbf{100.00\% (78/78) identical ordering} across all three retrieval channels (chunks 78/78, entities 78/78, relations 78/78); the single $+1/-1$ answer swap reflects non-zero LLM sampling variance on identical prompts.
\item \textbf{Relation-level ranking peak:} Weighting relations with \texttt{recency\_trust} while keeping historical chunks accessible (\texttt{signals\_relation\_only}) achieved the highest overall score (\textbf{76/78, 97.44\%}), hitting 98.3\% (57/58) on current-state updates and 100.0\% (14/14) on historical/comparative questions.
\item \textbf{The destructive-overwrite cliff (and small-model contrast):} Applying hard chunk-level suppression (\texttt{min\_signal=-0.2}) drove stale-session chunk contamination from 50.0\% to \textbf{0.00\%} and raised abstention accuracy to \textbf{100.0\% (6/6)}, while holding current-state accuracy at 96.5\% (56/58). Yet on the 14 historical/comparative questions (e.g., ``What was my \emph{previous} personal best time for the charity 5K run?'' or ``Did I switch to more water?''), suppressing older chunks collapsed accuracy from \textbf{14/14 (100.0\%) down to 4/14 (28.6\%)} (exact two-sided McNemar $p = 0.0020$; head-to-head vs \texttt{signals\_relation\_only} $-12.82$ pts, $p = 0.0063$), plus one cumulative counting question requiring both sessions. Contrasting this with our local Ollama \texttt{qwen3:8b} 4-instance probe (\texttt{reports/signals\_longmemeval\_qwen3\_8b.md}), where hard chunk suppression boosted current-state accuracy from \textbf{2/4 (50.0\%) to 4/4 (100.0\%, +50.0 pts)}, clarifies the exact role of chunk filtering: smaller models benefit sharply from removing conflicting stale text on current-state queries, whereas unconditionally deleting or overwriting history destroys retrospective reasoning. Making \texttt{min\_signal} a non-destructive, query-time opt-in resolves both regimes on the same store.
\end{enumerate}

\subsection{Suite 3: Multi-Year Boeing 10-K Hub-Bleed, Retraction Recovery, and Zero-\textnormal{\texttt{DELETE}} Tombstoning}
\label{sec:eval_boeing}

\begin{figure}[t]
  \centering
  \includegraphics[width=0.98\linewidth]{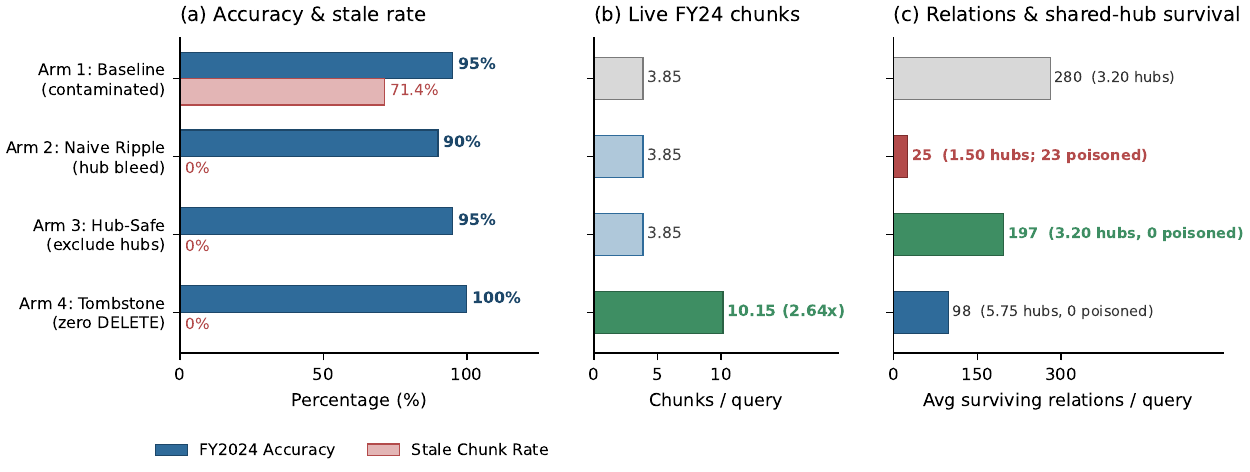}
  \caption{Suite 3 (5 Boeing 10-K filings, 20 FY2024 questions): (a) FY2024 accuracy and stale chunk contamination across all four paired arms; (b) Live FY2024 chunk recall per query, showing pre-\texttt{top\_k} \texttt{UPDATE}-only tombstoning multiplying live chunks by $2.64\times$ ($3.85 \to 10.15$) to reach 100.0\% unanimous accuracy; (c) Surviving relations and shared-hub counts per query, showing naive hub-bleed collateral damage in Arm 2 (23/36 hubs poisoned, $-91.0\%$ relations) eliminated completely by \texttt{exclude\_shared\_hubs=True} in Arm 3.}
  \label{fig:boeing_4arm}
\end{figure}

To stress-test source governance on dense multi-year corporate disclosures, we indexed all five Boeing SEC Form 10-K filings (\texttt{FY2006}, \texttt{FY2012}, \texttt{FY2018}, \texttt{FY2020}, \texttt{FY2024}; 139{,}169 chars $\to$ 73 chunks at \texttt{chunk\_chars=2400}, \texttt{gleaning\_passes=1}, 180 entities, 402 relations, 36 shared cross-era hubs appearing in FY2024 and at least one stale filing). We authored 20 current-state FY2024 questions (all 59 gold key phrases programmatically verified verbatim in \texttt{05\_Boeing\_10K\_FY2024.txt}) and ran four paired arms over the same frozen graph and frozen query keywords (\texttt{mode="mix"}, \texttt{top\_k=8}, unlimited context, \$2.6915 total spend). Between Arms 2$\to$3 and Arms 3$\to$4 we retracted all source signals via \texttt{clear\_source\_signal()} and audited residuals. Table~\ref{tab:boeing_4arm} and Figure~\ref{fig:boeing_4arm} summarise the results.

\begin{table}[t]
\centering
\footnotesize
\setlength{\tabcolsep}{3.5pt}
\caption{Suite 3: Paired 4-arm ablation over all five Boeing SEC 10-K filings (20 verbatim-verified FY2024 questions, \texttt{google/gemini-3.6-flash}, independent 3-judge majority panel).}
\label{tab:boeing_4arm}
\begin{tabularx}{\linewidth}{@{}Yrrrrrrr@{}}
\toprule
Arm & Accuracy & Stale \% & Live FY24/Q & Ents/Q & Rels/Q & Hubs/Q & Poisoned Hubs \\
\midrule
Arm 1: Baseline (contaminated) & 19/20 (95\%) & 71.38\% & 3.85 & 8.00 & 280.3 & 3.20 & 0 / 36 (0\%) \\
Arm 2: Naive ripple (hub bleed) & 18/20 (90\%) & 0.00\% & 3.85 & 2.65 & 25.3 & 1.50 & \textbf{23 / 36 (63.9\%)} \\
Arm 3: Hub-safe (\texttt{exclude\_hubs}) & 19/20 (95\%) & 0.00\% & 3.85 & 5.40 & 197.0 & 3.20 & \textbf{0 / 36 (0\%)} \\
Arm 4: Tombstoned (zero \texttt{DELETE}) & \textbf{20/20 (100\%)} & \textbf{0.00\%} & \textbf{10.15} & \textbf{8.00} & 98.0 & \textbf{5.75} & \textbf{0 / 36 (0\%)} \\
\bottomrule
\end{tabularx}
\end{table}

Every governance mechanism behaves exactly as predicted mathematically:
\begin{itemize}
\item \textbf{Quantifying naive hub bleed (Arm 2):} Emitting negative \texttt{source\_trust} across the four stale filings with \texttt{exclude\_shared\_hubs=False} cleared stale chunks (71.38\% $\to$ 0.00\%) but poisoned \textbf{23 of 36 (63.9\%)} shared cross-era hubs below the $-0.2$ retrieval floor (e.g., \texttt{Boeing Shareholders} $-1.000000$, \texttt{Boeing Commercial Airplanes} $-1.000000$, \texttt{Boeing Defense, Space \& Security} $-0.999329$, \texttt{Boeing KC-46 Tanker} $-0.999753$, \texttt{Boeing 737 MAX} $-0.986614$). Surviving relations collapsed by \textbf{91.0\%} ($280.3 \to 25.3$/Q), shared hubs/Q fell by 53.1\% ($3.20 \to 1.50$), and answer accuracy dropped $-5.0$ pts to 18/20 (failing \texttt{q10\_backlog\_figures}).
\item \textbf{Built-in hub protection and exact retraction (Arm 3):} After retracting Arm 2 via \texttt{clear\_source\_signal()} (verified max residual \textbf{0.000000} across all 73 document chunks and 180 entities), re-emitting with \texttt{exclude\_shared\_hubs=True} held all \textbf{36/36 (100.0\%)} shared hubs at exactly \texttt{+0.000000}, restored shared hubs/Q to $3.20$ and surviving relations to $197.0$/Q, kept stale chunks at 0.00\%, and recovered accuracy to 19/20 (95.0\%).
\item \textbf{Why pre-\textnormal{\texttt{top\_k}} \textnormal{\texttt{UPDATE}}-only tombstoning beats post-\textnormal{\texttt{top\_k}} filtering (Arm 4):} Notice that Arms 1, 2, and 3 all delivered only \textbf{3.85} live FY2024 chunks per query because stale chunks still consumed slots inside \texttt{pgvector}'s initial \texttt{top\_k=8} retrieval before signal filtering ran. After clearing Arm 3 signals (again \textbf{0.000000} residual) and soft-tombstoning the four stale filings via \texttt{tombstone\_document()} (59 chunks tombstoned across 4 calls in 258.6--441.5\,ms each; repeat call verified idempotent with all counts $0$; \textbf{73/73 document rows preserved with zero SQL \textnormal{\texttt{DELETE}}s}), pre-\texttt{top\_k} vector exclusion lifted live FY2024 chunks/Q by \textbf{2.64$\times$} ($3.85 \to 10.15$) and shared hubs/Q to $5.75$, unlocking the final missed question (\texttt{q16\_spirit\_aerosystems\_acquisition}) to reach \textbf{20/20 (100.0\%) unanimous 3/3 accuracy} across all three independent judges. Batched \texttt{include\_provenance=True} achieved \textbf{1.0000 accuracy} across every retrieved item (160/160 entities and 1{,}960/1{,}960 relations; 0 stale \texttt{doc\_key} leaks).
\end{itemize}

\subsection{Suite 4: Paired Auto-Salience Across Model Scales on LoCoMo}
\label{sec:eval_locomo}

Passive access-driven reinforcement (\texttt{auto\_reinforce\_salience=True}, 14-day half-life) boosts entities and relations as they are retrieved across queries. We tested it paired on official Snap Research LoCoMo \citep{maharana2024locomo} at two model scales:
\begin{itemize}
\item \textbf{Local 8B (\textnormal{\texttt{qwen3:8b}}, Conv 0, 8 sessions, 57 entities, 52 relations, 44 QAs across all 5 categories, \$0.00):} Baseline scored 32/44 (72.7\%); enabling \texttt{auto\_reinforce\_salience=True} with context tags rose \textbf{+4.5 pts to 34/44 (77.3\%, +4/$-$2/=38)}, gaining on Multi-Hop ($50\% \to 60\%$), Temporal ($60\% \to 70\%$), and Single-Hop ($90\% \to 100\%$).
\item \textbf{Frontier \textnormal{\texttt{gemini-3.6-flash}} (6 conversations, 156 sessions, 1{,}157 QAs $\times$ 2 arms = 2{,}314 answers, independent 3-judge majority agreement 96.2\%--99.4\%, \$24.57):} Baseline scored \textbf{1{,}001/1{,}157 (86.5\%)} across all 5 categories (84.0\% Cat 1--4), whereas passive auto-salience scored \textbf{995/1{,}157 (86.0\%, $-0.5$ pts, +22/$-$28/=1{,}107; 82.8\% Cat 1--4)}. Notably, Adversarial abstention improved \textbf{+1.5 pts} ($94.8\% \to 96.3\%$, $+7/-3$), while Multi-Hop ($-1.7$ pts) and Temporal ($-1.7$ pts) edged down slightly.
\end{itemize}
This cross-scale contrast is an informative boundary condition: passive retrieval salience helps capacity-constrained local models stay anchored on core conversational entities and aids adversarial calibration, but on topic-shuffled benchmark evaluation where consecutive questions jump arbitrarily across 30+ sessions (unlike temporally clustered human sessions), reinforcing entities from question $i$ slightly perturbs ranking for unrelated question $i+1$. Accordingly, \texttt{auto\_reinforce\_salience} remains opt-in rather than default.

\subsection{Suite 7: Semantic Concept Overlay, Historical Leakage Safety, and Self-Auditing Ontology}
\label{sec:eval_concepts}

We evaluated the full v1.23 Concept overlay, v1.24 Self-Auditing Ontology, and v1.26/v1.27 supersession auto-demote bridge end-to-end on real chronological excerpts from all five Boeing 10-K filings (\texttt{FY2006}--\texttt{FY2024}; 16 chunks, 48 entities, 77 relations with 98.7\% carrying explicit validity intervals, 6 Leiden communities; \$1.6670 total spend).

\paragraph{Part A1: Structural overlay telemetry.}
Seeding 5 locked domain concepts and running \texttt{build\_concepts(synthesize\_dossiers=True)} produced \textbf{30 active concepts} (5/5 locked preserved + 25 induced, 7 alias merges), 3 hierarchy DAG edges (\texttt{is\_a}=1, \texttt{part\_of}=2, max depth 1) with \textbf{0 cycles verified by Kahn topological sort}, 49 lateral associations (\texttt{relates\_to}=43, \texttt{depends\_on}=5, \texttt{contrasts\_with}=1), \textbf{47/48 (97.9\%)} entity grounding, 69 grounded relations, 29 community-concept bridges, and 23 synthesised dossiers (54 evidence-cited claims, 1 tension, 23/23 temporal evolution narratives).

\begin{figure}[t]
  \centering
  \includegraphics[width=0.98\linewidth]{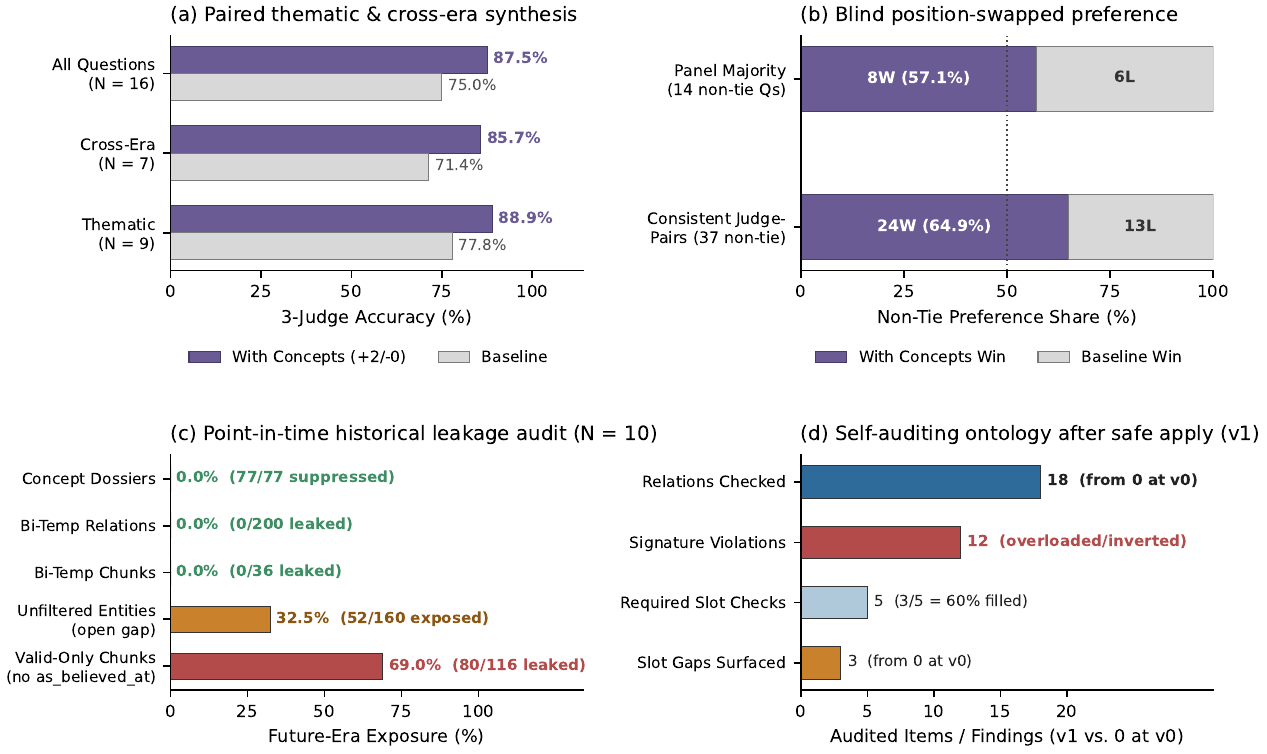}
  \caption{Suite 7 (Boeing 5$\times$ 10-K): (a) Paired thematic/cross-era accuracy gain (+12.5 pts, zero regressions); (b) Blind position-swapped preference showing 57.1\% panel majority (8W/6L) and 64.9\% consistent judge-pair win rate (24W/13L); (c) Bi-temporal historical leakage audit confirming 100\% dossier suppression (77/77), 0\% future relations (0/200), and 0\% bi-temporal future chunks (0/36 vs.\ 69.0\% valid-time-only) while exposing the open entity-vertex gap (32.5\%); (d) Ontology self-audit transition from vacuous \texttt{v0} (0 checks) to active \texttt{v1} structural enforcement (12 signature violations and 3 required slot gaps).}
  \label{fig:concepts_ontology}
\end{figure}

\paragraph{Part A2: Paired thematic and cross-era synthesis (16 questions).}
Over the frozen graph and frozen query keywords (\texttt{mode="mix"}, \texttt{top\_k=8}, unlimited tokens), we evaluated 16 verbatim-grounded questions (7 \texttt{cross\_era\_trajectory}, 9 \texttt{thematic\_synthesis}) with both absolute 3-judge correctness and blind position-swapped pairwise preference (each pair judged twice with labels reversed; order-dependent contradictions discarded as inconsistent). As Table~\ref{tab:concepts_ontology} and Figure~\ref{fig:concepts_ontology}a show, enabling \texttt{use\_concepts=True} lifted absolute 3-judge accuracy by \textbf{+12.5 pts} (\textbf{12/16 = 75.0\% $\to$ 14/16 = 87.5\%, +2/$-$0/=14}, zero regressions: cross-era $71.4\% \to 85.7\%$, thematic $77.8\% \to 88.9\%$). On blind position-swapped comparisons, \texttt{with\_concepts} won \textbf{8 vs 6} (2 ties, 0 inconsistent; \textbf{57.1\%} non-tie win rate, with 6 of 8 wins unanimous 3--0) at the panel-majority level and \textbf{24 vs 13} (3 ties, 8 inconsistent; \textbf{64.9\%} non-tie win rate) across consistent judge-pairs, with all three independent judges individually favouring \texttt{with\_concepts} (\texttt{deepseek-v4.1-flash} 9--5, \texttt{qwen3.8-flash} 8--6, \texttt{gpt-oss-120b} 7--2).

\begin{table}[t]
\centering
\footnotesize
\setlength{\tabcolsep}{4pt}
\caption{Suite 7: End-to-end frontier evaluation of the Semantic Concept Overlay (Part A), Bi-Temporal Dossier Suppression (Part A3), Self-Auditing Ontology (Part B1), and Supersession Auto-Demote Bridge (Part B2) over five Boeing SEC 10-K filings (\texttt{google/gemini-3.6-flash}, independent 3-judge panel).}
\label{tab:concepts_ontology}
\begin{tabularx}{\linewidth}{@{}L{2.5cm} Y L{2.6cm} L{3.1cm}@{}}
\toprule
Part & Metric & Baseline / Before & Treatment / After \\
\midrule
A2: Synthesis ($N{=}16$) & 3-judge accuracy (All / Cross-Era / Thematic) & 75.0 / 71.4 / 77.8\% & \textbf{87.5 / 85.7 / 88.9\%} (+12.5) \\
A2: Pairwise ($48$ pairs) & Panel majority / Consistent pair non-tie win & 42.9\% / 35.1\% & \textbf{57.1\% (8W/6L) / 64.9\% (24W/13L)} \\
\midrule
A3: Point-in-Time & Concept dossier suppression (\texttt{as\_of} \& bi-temp) & 0/7 control (leaks 2024) & \textbf{77/77 (100.0\%)} \\
A3: Point-in-Time & Bi-temp future rels / future chunks & 80/116 (69.0\% valid-only) & \textbf{0/200 (0.0\%) / 0/36 (0.0\%)} \\
A3: Channel Audit & Unfiltered entity vertices / Answer leak flag & -- & 52/160 (32.5\%) / 1/10 (10\%)\textsuperscript{$\dagger$} \\
\midrule
B1: Safe Apply & Persisted version / Low-tier rules promoted & v0 / 0 & \textbf{v1 / 11} (0 med/high) \\
B1: Audit & Signature-checked rels / Violations surfaced & 0 / 0 (100\% vacuous) & \textbf{18 / 12} (33.3\% compliant) \\
B1: Audit & Required slot checks / Gaps / Coverage & 0/0 / 0 / 0.9927 & \textbf{3/5 (60.0\%) / 3 / 0.6527} \\
\midrule
B2: Auto-Demote & Superseded Edge 78 / Winning Edge 79 \texttt{trust} & 0.000 / 0.000 & \textbf{$-0.635149$ (err 0.0) / 0.000} \\
\bottomrule
\multicolumn{4}{@{}p{\linewidth}@{}}{\scriptsize\textsuperscript{$\dagger$}Zero answers (0/10) named any specific post-cutoff event; 5/5 \texttt{as\_of="2006"} and 4/5 \texttt{as\_of="2012"} answers were completely clean. One \texttt{as\_of="2012"} answer (\texttt{bt09}) added a caveat referencing ``2024'' entity descriptions exposed through the unfiltered entity-vertex channel.}
\end{tabularx}
\end{table}

\paragraph{Part A3: Bi-temporal historical dossier suppression and forensic discovery.}
Across 10 point-in-time queries (5 at \texttt{as\_of="2006"} and 5 at \texttt{as\_of="2012"}), a current-state control confirmed that 7/8 retrieved concepts carry post-2012 markers (\texttt{Alaska Airlines}, \texttt{door plug}, \texttt{IAM 751}, \texttt{COVID-19}, \texttt{737 MAX}, \texttt{737-9}, \texttt{777X}). Enabling historical mode suppressed \textbf{77/77 (100.0\%)} eligible concept dossiers, leaked \textbf{0/200 (0.0\%)} future relations, and leaked \textbf{0/36 (0.0\%)} bi-temporal future chunks (whereas valid-time-only without \texttt{as\_believed\_at} leaked \textbf{80/116 = 69.0\%} future chunks, confirming why both temporal axes are needed). Crucially, our forensic instrumentation uncovered an open secondary channel: \texttt{query\_data()} does not yet filter the \texttt{entities} vertex list by \texttt{as\_believed\_at}, exposing 52/160 (32.5\%) post-cutoff entity vertices and 1 concept schema marker. While 0/10 answers named any specific post-cutoff event (5/5 CLEAN at 2006, 4/5 CLEAN at 2012), one 2012 answer (\texttt{bt09}) added a meta-caveat referencing ``2024'' entity descriptions. Reporting this honestly pinpoints belief-time entity filtering as an immediate hardening target.

\paragraph{Part B1 \& B2: Self-auditing ontology and supersession auto-demote bridge.}
\texttt{discover\_ontology(auto\_apply="none")} proposed 1 \texttt{high}-risk predicate alias, 1 \texttt{high}-risk exclusive group (\texttt{[decreased\_revenues\_at, increased\_revenues\_at]}, dry-run preview = 1 superseded edge), 1 \texttt{medium}-risk concept split (\texttt{Commercial Aircraft Programs} $\to$ Narrow-Body / Wide-Body), and 11 \texttt{low}-risk rules (3 predicate signatures, 6 concept slots, 2 disjointness rules). Safe-tier promotion (\texttt{allowed\_risk\_tiers=("low",)}) applied strictly the 11 low-risk rules (0 medium/high promoted), bumped \texttt{ontology\_specs} to \texttt{v1} (fresh-client reload verified \texttt{passed=True}), and turned \texttt{audit\_ontology()} from vacuous 0-check compliance (0.9927) into active enforcement: checking 18 relations surfaced \textbf{12 real signature violations} (including an overloaded \texttt{operates} predicate and an inverted extraction error \texttt{Defense, Space \& Security --[recorded\_charges\_on]--> Boeing}), while required slot checks surfaced 3 concrete gaps (60.0\% filled, coverage 0.6527). Finally, Part B2 confirmed the \texttt{auto\_demote\_superseded\_signals} bridge with zero manual signal calls: real \texttt{gemini-3.6-flash} ingestion of two verbatim FY2024 737-9 excerpts (grounding $\to$ return to service) superseded Edge 78 with Edge 79 and automatically set Edge 78's \texttt{trust} to \textbf{$-0.635149$} ($\tanh(-0.75)$, absolute error \textbf{0.000000}), leaving Edge 79 and both endpoints strictly at \texttt{0.000000}.

\subsection{Suites 5 \& 6: Provenance Invariants and Multi-Tenant Concurrency Stress}
\label{sec:eval_scale}

\paragraph{Suite 5 (v1.27 5-invariant governance verification, \$0.00, 7.85\,s):}
Across real Boeing FY2006/FY2018/FY2020/FY2024 excerpts and Wikipedia dedup probes (local \texttt{nomic-embed-text}, 0 LLM calls), all five invariants passed: (1) batched \texttt{include\_provenance=True} achieved \textbf{1.0000 precision and recall} across 13/13 entities and 12/12 relations (+13.6\,ms latency overhead, 125.38\,ms $\to$ 138.96\,ms; absent by default); (2) vector \texttt{distance} and \texttt{similarity} over 40 chunks and 65 entities verified max $|\text{similarity} - (1 - \text{distance})| = \mathbf{0.00 \times 10^0}$ with 100\% monotonic ordering; (3) explicit \texttt{doc\_key} dedup skipped unchanged FY2024 in \textbf{0.63\,ms} (0 embed calls) and rotated vertex IDs cleanly on modification; (4) stepwise \texttt{UPDATE}-only tombstoning dropped stale chunk leak from 75.0\% (15/20) to 0.0\% (0/5), shrank \texttt{Boeing}'s provenance strictly from 4 filings to 1 (\texttt{FY2024}), preserved 4/4 document rows (0 \texttt{DELETE}s), and ran idempotently in 0.36\,ms; and (5) a mirror space (\texttt{boeing\_mirror}) experienced 0/4 tombstones and 0/13 dormant entities.

\begin{figure}[t]
  \centering
  \includegraphics[width=0.98\linewidth]{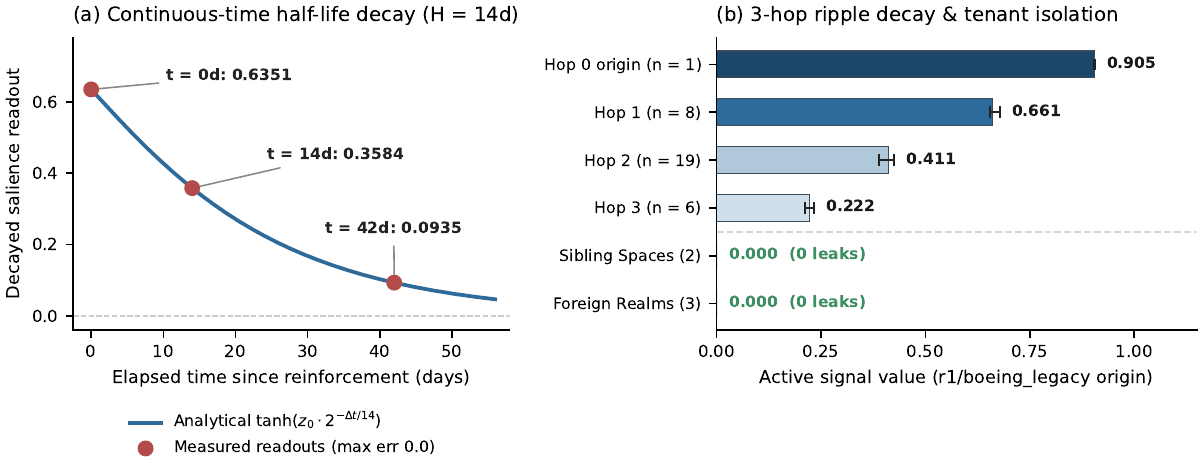}
  \caption{(a) Suite 1 continuous-time exponential decay curve ($H=14$ days) overlaid with exact measured readouts at $t=0, 14, 42$\,d (max error $0.000000$); (b) Suite 6 multi-tenant 3-hop ripple attenuation in \texttt{r1/boeing\_legacy} (bars show hop means with min--max whiskers) alongside strict \texttt{0.000000} isolation in sibling spaces and foreign realms sharing the same entity name.}
  \label{fig:ripple_decay}
\end{figure}

\paragraph{Suite 6 (6-partition multi-tenant concurrency and ripple stress, \$0.00):}
We provisioned 2 disposable realms (\texttt{schema\_per\_realm=True}) $\times$ 3 spaces = 6 tenant partitions containing 150 real chunks, 315 entities, 527 relations, and 807 \texttt{doc\_mentions} edges (indexed at 2.49 chunks/s). Launching 24 simultaneous \texttt{query\_data(mode="mix", top\_k=10, include\_provenance=True)} coroutines via \texttt{asyncio.gather()} across all 6 partitions sustained \textbf{14.62 queries/s} (1.642\,s wall time, p50 1{,}441.2\,ms, p95 1{,}615.0\,ms) with \textbf{0/0/0 (0.0\%)} cross-realm and cross-space leakage, \textbf{24/24 (100.0\%)} \texttt{pgvector} HNSW Recall@5 and Recall@10, and 0 missing or cross-tenant provenance entries across 240 entities and 2{,}108 relations. Emitting a 3-hop entity ripple on shared entity \texttt{Commercial Airplanes} inside \texttt{r1/boeing\_legacy} (118.4\,ms, 33 targets) exhibited strict monotonic attenuation across hops (Figure~\ref{fig:ripple_decay}b: hop-0 $0.9051 >$ hop-1 $0.6606 >$ hop-2 $0.4114 >$ hop-3 $0.2218$), while sibling spaces (\texttt{r1/boeing\_modern}) and foreign realms (\texttt{r2/boeing\_pandemic}) sharing the exact same entity name stayed strictly at \textbf{0.000000} (0 leaked vertices across 5 other partitions). Retracting both entity and source ripples (184.9\,ms) left a maximum residual of \textbf{0.000000} across all 465 audited vertices.

\section{Limitations and Future Work}
\label{sec:limitations}

Our empirical findings establish both what works today and where open boundaries remain:
\begin{enumerate}
\item \textbf{Sample sizes and single-run variance:} While Suite 2 covers all 78 LongMemEval \texttt{knowledge-update} instances and Suite 4 covers 1{,}157 LoCoMo questions, the Boeing 10-K suites test 20 current-state questions (Suite 3), 16 thematic/cross-era questions (Suite 7 Part A2), and 10 historical probes (Suite 7 Part A3) in single indexed runs. Larger multi-domain regulatory and legal corpora remain necessary to confirm effect-size stability.
\item \textbf{Belief-time filtering on entity vertices:} Suite 7 Part A3 demonstrated that while concept dossiers (77/77), relations (0/200), and bi-temporal chunks (0/36) achieve zero future leakage, unfiltered entity-vertex descriptions still surfaced post-cutoff text on 32.5\% (52/160) of retrieved entity slots. Adding \texttt{t\_created} / \texttt{as\_believed\_at} gating (and per-epoch entity summaries) to the entity channel will close that final gap.
\item \textbf{Workload-dependent auto-salience:} Suite 4 showed that unconstrained passive access-salience hurts topic-shuffled benchmarks slightly ($-0.5$ pts on frontier LoCoMo) even while helping local 8B models ($+4.5$ pts). Future work should scope passive salience to explicit session windows rather than global cross-topic evaluations.
\item \textbf{Two formal next-generation extensions:} Two architectural specifications build directly on the living-memory substrate presented here and are tracked openly in our repositories:
\begin{itemize}
\item \emph{Probabilistic Factor Graph Inference} (\texttt{post-graph\#14}, \texttt{post-graph-rag\#20}): layering discrete factor graphs and damped log-space Loopy Belief Propagation \citep{kschischang2001factorgraphs} over PostgreSQL to perform joint latent source-reliability truth-finding \citep{yin2008truthfinder} and expose calibrated marginal uncertainty (\texttt{[p=..., entropy=..., conflict=...]}) during synthesis, composing with Signals via bounded logit priors.
\item \emph{Predicted vs.\ Actual Value Learning} (\texttt{post-graph\#15}, \texttt{post-graph-rag\#21}): attaching an append-only outcome ledger, time-decayed EWMA realised-value estimates, zero-LLM three-factor value prediction ($\hat{V}$), and attribution-weighted prediction-error credit backpropagation \citep{sutton2018rl} directly onto Signals so agent memory learns which sources and concepts deliver real downstream utility.
\end{itemize}
\end{enumerate}

\section{Conclusion}
\label{sec:conclusion}

An agent memory graph that only ingests and queries is incomplete: real deployments accumulate outdated filings, conflicting updates, shared cross-era entities, shifting domain abstractions, and schema defects while operating under strict audit and permission boundaries. By extending \texttt{post-graph-rag} and \texttt{post-graph} inside a single PostgreSQL database with continuous-time decaying Signals, three-layer acyclic Concept overlays, risk-tiered self-auditing ontologies, batched provenance, and strictly \texttt{UPDATE}-only document tombstoning, we demonstrate that non-destructive storage and reversible, query-time governance need not trade off against retrieval quality. Paired evaluations across seven suites show exact zero-signal neutrality (78/78), exact zero-residual retraction (0.000000 across 465 vertices), 100\% shared-hub protection against 91\% relation collapse, 100\% unanimous FY2024 accuracy under zero-\texttt{DELETE} pre-\texttt{top\_k} tombstoning, +12.5-point thematic synthesis gains from concepts with 100\% historical dossier suppression, and 14.62 QPS zero-leak multi-tenant concurrency, all while honestly documenting the destructive-overwrite cliff ($p = 0.0020$), topic-shuffled salience trade-offs, and entity-channel temporal leakage that guide the next iteration of governed agent memory.


\begin{thebibliography}{33}

\bibitem[Anderson et~al.(2004)]{anderson2004actr}
John~R. Anderson, Daniel Bothell, Michael~D. Byrne, Scott Douglass, Christian Lebiere, and Yulin Qin.
\newblock An integrated theory of the mind.
\newblock \emph{Psychological Review}, 111(4):1036--1060, 2004.

\bibitem[Anthropic(2024)]{anthropic2024mcp}
Anthropic.
\newblock Model Context Protocol (MCP) specification.
\newblock \url{https://modelcontextprotocol.io/}, 2024.

\bibitem[Apache~AGE(2024)]{apacheage}
Apache Software Foundation.
\newblock Apache AGE: A PostgreSQL extension that provides graph database functionality.
\newblock \url{https://age.apache.org/}, 2024.

\bibitem[Babaei~Giglou et~al.(2023)]{babaeigiglou2023llms4ol}
Hamed Babaei~Giglou, Jennifer D'Souza, and S\"oren Auer.
\newblock LLMs4OL: Large language models for ontology learning.
\newblock In \emph{Proceedings of the 22nd International Semantic Web Conference (ISWC)}, 2023.
\newblock \url{https://arxiv.org/abs/2307.16648}.

\bibitem[Bai et~al.(2025)]{bai2025autoschemakg}
Jiaxin Bai, Wei Fan, Qi~Hu, Qing Zong, Chunyang Li, Hong~Ting Tsang, Hongyu Luo, Yauwai Yim, Haoyu Huang, Xiao Zhou, Feng Qin, Tianshi Zheng, Xi~Peng, Xin Yao, Huiwen Yang, Leijie Wu, Yi~Ji, Gong Zhang, Renhai Chen, and Yangqiu Song.
\newblock AutoSchemaKG: Autonomous knowledge graph construction through dynamic schema induction from web-scale corpora.
\newblock \emph{arXiv preprint arXiv:2505.23628}, 2025.

\bibitem[Buneman et~al.(2001)]{buneman2001provenance}
Peter Buneman, Sanjeev Khanna, and Wang-Chiew Tan.
\newblock Why and where: A characterization of data provenance.
\newblock In \emph{Proceedings of the 8th International Conference on Database Theory (ICDT)}, pages 316--330, 2001.

\bibitem[Chhikara et~al.(2025)]{chhikara2025mem0}
Prateek Chhikara, Dev Khant, Saket Aryan, Taranjeet Singh, and Deshraj Yadav.
\newblock Mem0: Building production-ready AI agents with scalable long-term memory.
\newblock \emph{arXiv preprint arXiv:2504.19413}, 2025.

\bibitem[Collins and Loftus(1975)]{collins1975spreading}
Allan~M. Collins and Elizabeth~F. Loftus.
\newblock A spreading-activation theory of semantic processing.
\newblock \emph{Psychological Review}, 82(6):407--428, 1975.

\bibitem[Edge et~al.(2024)]{edge2024graphrag}
Darren Edge, Ha~Trinh, Newman Cheng, Joshua Bradley, Alex Chao, Apurva Mody, Steven Truitt, and Jonathan Larson.
\newblock From local to global: A Graph RAG approach to query-focused summarization.
\newblock \emph{arXiv preprint arXiv:2404.16130}, 2024.

\bibitem[Guo et~al.(2024)]{guo2024lightrag}
Zirui Guo, Lianghao Xia, Yanhua Yu, Tu~Ao, and Chao Huang.
\newblock LightRAG: Simple and fast retrieval-augmented generation.
\newblock \emph{arXiv preprint arXiv:2410.05779}, 2024.

\bibitem[Guti\'errez et~al.(2024)]{gutierrez2024hipporag}
Bernal~Jim\'enez Guti\'errez, Yiheng Shu, Yu~Gu, Michihiro Yasunaga, and Yu~Su.
\newblock HippoRAG: Neurobiologically inspired long-term memory for large language models.
\newblock In \emph{Advances in Neural Information Processing Systems (NeurIPS)}, 2024.

\bibitem[Guti\'errez et~al.(2025)]{gutierrez2025hipporag2}
Bernal~Jim\'enez Guti\'errez, Yiheng Shu, Weijian Qi, Sizhe Zhou, and Yu~Su.
\newblock From RAG to memory: Non-parametric continual learning for large language models.
\newblock In \emph{Proceedings of the 42nd International Conference on Machine Learning (ICML)}, 2025.
\newblock \url{https://arxiv.org/abs/2502.14802}.

\bibitem[Han et~al.(2025)]{han2025tgrag}
Jiale Han, Austin Cheung, Yubai Wei, Zheng Yu, Xusheng Wang, Bing Zhu, and Yi~Yang.
\newblock RAG meets temporal graphs: Time-sensitive modeling and retrieval for evolving knowledge.
\newblock \emph{arXiv preprint arXiv:2510.13590}, 2025.

\bibitem[Jensen and Snodgrass(1999)]{jensen1999temporal}
Christian~S. Jensen and Richard~T. Snodgrass.
\newblock Temporal data management.
\newblock \emph{IEEE Transactions on Knowledge and Data Engineering}, 11(1):36--44, 1999.

\bibitem[Jiang et~al.(2026)]{jiang2026synapse}
Hanqi Jiang, Junhao Chen, Yi~Pan, Ling Chen, Weihang You, Yifan Zhou, Ruidong Zhang, Alexander Sikora, Lizhou Zhao, Yohannes Abate, and Tianming Liu.
\newblock SYNAPSE: Empowering LLM agents with episodic-semantic memory via spreading activation.
\newblock \emph{arXiv preprint arXiv:2601.02744}, 2026.

\bibitem[Knublauch and Kontokostas(2017)]{knublauch2017shacl}
Holger Knublauch and Dimitris Kontokostas.
\newblock Shapes Constraint Language (SHACL).
\newblock W3C Recommendation, \url{https://www.w3.org/TR/shacl/}, 2017.

\bibitem[Kschischang et~al.(2001)]{kschischang2001factorgraphs}
Frank~R. Kschischang, Brendan~J. Frey, and Hans-Andrea Loeliger.
\newblock Factor graphs and the sum-product algorithm.
\newblock \emph{IEEE Transactions on Information Theory}, 47(2):498--519, 2001.

\bibitem[Maharana et~al.(2024)]{maharana2024locomo}
Adyasha Maharana, Dong-Ho Lee, Sergey Tulyakov, Mohit Bansal, Francesco Barbieri, and Yuwei Fang.
\newblock Evaluating very long-term conversational memory of LLM agents.
\newblock In \emph{Proceedings of the 62nd Annual Meeting of the Association for Computational Linguistics (ACL)}, 2024.

\bibitem[Malkov and Yashunin(2020)]{malkov2020hnsw}
Yu.~A. Malkov and D.~A. Yashunin.
\newblock Efficient and robust approximate nearest neighbor search using hierarchical navigable small world graphs.
\newblock \emph{IEEE Transactions on Pattern Analysis and Machine Intelligence}, 42(4):824--836, 2020.

\bibitem[Packer et~al.(2023)]{packer2023memgpt}
Charles Packer, Sarah Wooders, Kevin Lin, Vivian Fang, Shishir~G. Patil, Ion Stoica, and Joseph~E. Gonzalez.
\newblock MemGPT: Towards LLMs as operating systems.
\newblock \emph{arXiv preprint arXiv:2310.08560}, 2023.

\bibitem[Park et~al.(2023)]{park2023generative}
Joon~Sung Park, Joseph~C. O'Brien, Carrie~J. Cai, Meredith~Ringel Morris, Percy Liang, and Michael~S. Bernstein.
\newblock Generative agents: Interactive simulacra of human behavior.
\newblock In \emph{Proceedings of the 36th Annual ACM Symposium on User Interface Software and Technology (UIST)}, 2023.

\bibitem[pgvector(2024)]{pgvector}
Andrew Kane.
\newblock pgvector: Open-source vector similarity search for Postgres.
\newblock \url{https://github.com/pgvector/pgvector}, 2024.

\bibitem[Rajah(2026)]{rajah2026postgraphrag}
Chandan Rajah.
\newblock post-graph-rag: A PostgreSQL-native bi-temporal Graph RAG engine with temporal grounding at synthesis.
\newblock \emph{arXiv preprint arXiv:2608.24921}, 2026.

\bibitem[Rasmussen et~al.(2025)]{rasmussen2025zep}
Preston Rasmussen, Pavlo Paliychuk, Travis Beauvais, Jack Ryan, and Daniel Chalef.
\newblock Zep: A temporal knowledge graph architecture for agent memory.
\newblock \emph{arXiv preprint arXiv:2501.13956}, 2025.

\bibitem[Rusu et~al.(2026)]{rusu2026forgetting}
Theo Rusu, Sourena Khanzadeh, and Manar Alalfi.
\newblock Selective forgetting: A graph-based memory framework for long-term LLM agents.
\newblock \emph{arXiv preprint arXiv:2608.28978}, 2026.

\bibitem[Sarthi et~al.(2024)]{sarthi2024raptor}
Parth Sarthi, Salman Abdullah, Aditi Tuli, Shubh Khanna, Anna Goldie, and Christopher~D. Manning.
\newblock RAPTOR: Recursive abstractive processing for tree-organized retrieval.
\newblock In \emph{International Conference on Learning Representations (ICLR)}, 2024.
\newblock \url{https://arxiv.org/abs/2401.18059}.

\bibitem[Sutton and Barto(2018)]{sutton2018rl}
Richard~S. Sutton and Andrew~G. Barto.
\newblock \emph{Reinforcement Learning: An Introduction}.
\newblock MIT Press, 2nd edition, 2018.

\bibitem[Traag et~al.(2019)]{traag2019leiden}
V.~A. Traag, L.~Waltman, and N.~J. van Eck.
\newblock From Louvain to Leiden: Guaranteeing well-connected communities.
\newblock \emph{Scientific Reports}, 9(1):5233, 2019.

\bibitem[Trajanoska et~al.(2023)]{trajanoska2023kgllm}
Milena Trajanoska, Riste Stojanov, and Dimitar Trajanov.
\newblock Enhancing knowledge graph construction using large language models.
\newblock \emph{arXiv preprint arXiv:2305.04676}, 2023.

\bibitem[Wu et~al.(2024)]{wu2024longmemeval}
Di~Wu, Hongwei Wang, Wenhao Yu, Yuwei Zhang, Kai-Wei Chang, and Dong Yu.
\newblock LongMemEval: Benchmarking chat assistants on long-term interactive memory.
\newblock \emph{arXiv preprint arXiv:2410.10813}, 2024.

\bibitem[Xu et~al.(2025)]{xu2025amem}
Wujiang Xu, Zujie Liang, Kai Mei, Hang Gao, Juntao Tan, and Yongfeng Zhang.
\newblock A-MEM: Agentic memory for LLM agents.
\newblock \emph{arXiv preprint arXiv:2502.12110}, 2025.

\bibitem[Yin et~al.(2008)]{yin2008truthfinder}
Xiaoxin Yin, Jiawei Han, and Philip~S. Yu.
\newblock Truth discovery with multiple conflicting information providers on the web.
\newblock \emph{IEEE Transactions on Knowledge and Data Engineering}, 20(6):796--808, 2008.

\bibitem[Zhang and Soh(2024)]{zhang2024edc}
Bo-Wen Zhang and Harold Soh.
\newblock Extract, define, canonicalize: An LLM-based framework for knowledge graph construction.
\newblock In \emph{Proceedings of the 2024 Conference on Empirical Methods in Natural Language Processing (EMNLP)}, 2024.
\newblock \url{https://arxiv.org/abs/2404.03868}.

\bibitem[Zhong et~al.(2024)]{zhong2024memorybank}
Wanjun Zhong, Lianghong Guo, Qiqi Gao, He~Ye, and Yanlin Wang.
\newblock MemoryBank: Enhancing large language models with long-term memory.
\newblock In \emph{Proceedings of the AAAI Conference on Artificial Intelligence (AAAI)}, 2024.
\newblock \url{https://arxiv.org/abs/2305.10250}.

\bibitem[Zhu et~al.(2024)]{zhu2023llmkg}
Yuqi Zhu, Xiaohan Wang, Jing Chen, Shuofei Qiao, Yixin Ou, Yunzhi Yao, Shumin Deng, Huajun Chen, and Ningyu Zhang.
\newblock LLMs for knowledge graph construction and reasoning: Recent capabilities and future opportunities.
\newblock \emph{World Wide Web}, 27(5):58, 2024.

\end{thebibliography}
\end{document}